\documentclass[a4paper,fleqn]{cas-dc}


\usepackage{amsmath,amssymb,amsfonts}
\usepackage{amsthm}
\usepackage{algorithm}
\usepackage{algpseudocode}
\usepackage{textcomp}
\usepackage{booktabs}
\usepackage{multirow}
\usepackage{hyperref}
\usepackage{xcolor}
\usepackage{listings}
\usepackage{caption}
\usepackage{graphicx}
\graphicspath{{./}{./images/}}
\usepackage{hyperref}

\usepackage[numbers]{natbib}
\usepackage{wrapfig}
\usepackage[T1]{fontenc}

\newtheorem{proposition}{Proposition}
\newtheorem{corollary}{Corollary}

\newtheorem*{remark}{Remark}

\DeclareUnicodeCharacter{2212}{\ensuremath{-}}
\begin{document}

\title{KOFIM: Kronecker-Outer Equivalence for Fisher Information Matrix Optimization and Redundancy Elimination}
\shorttitle{}

\author[1]{Maryam Arshad}
\ead{marshad.msee23seecs@seecs.edu.pk}

\author[1]{Muhammad Khuram Shahzad}
\ead{mkhurram.shahzad@seecs.edu.pk}

\shorttitle{Kronecker--Outer Equivalence for FIM-Block Computation}
\shortauthors{Arshad and Shahzad}

\address[1]{School of Electrical Engineering and Computer Science (SEECS), National University of Sciences and Technology (NUST), Islamabad, Pakistan}

\begin{abstract}
Second-order optimizers such as K-FAC, EKFAC, and AdaFisher exploit Fisher Information Matrix (FIM) curvature to improve optimization, but their practical use remains constrained by the computational and memory overhead of repeated Kronecker-based operations. Existing implementations of diagonal Kronecker-factored FIM blocks commonly rely on a sequence of tensor operations involving unsqueeze, Kronecker product, transpose, and flattening, although the computational redundancy of this pipeline has received limited attention. To address this gap, we propose the **Kronecker–Outer Equivalence**, a systems-level reformulation based on the standard vec–Kronecker identity that replaces the original Kronecker pipeline with an equivalent outer-product formulation. Under row-major vectorization, the proposed substitution preserves the exact FIM-block values while reducing intermediate tensor operations and allocations. The method is implemented as a local one-line replacement without modifying optimizer hyperparameters, training schedules, or the remaining optimization pipeline. We evaluate the approach through operation-level microbenchmarks, 27 paired AdaFisher configurations, three paired K-FAC training runs, and an exploratory Tiny Vision Transformer experiment. The optimized formulation achieves mean operation-level speedups of **5.50× on CPU and 1.70× on GPU**, while K-FAC FIM-block construction improves by **1.343×–1.558× (mean 1.41×)** and reaches **2.54×** in the Tiny ViT setting. No statistically significant accuracy differences are observed in the evaluated paired comparisons; however, the CIFAR-100/ResNet-50 setting shows a descriptive mean shift of **−0.64 percentage points** and remains inconclusive because only three seeds are available. These results demonstrate that implementation-level algebraic reformulation can reduce second-order optimization overhead without changing the underlying optimizer formulation.

\end{abstract}


\maketitle

\section{Introduction}
\label{sec:intro}

First order optimization methods like stochastic gradient descent (SGD) with momentum \cite{sutskever2013importance} and adaptive methods like Adam~\cite{kingma2015adam} are used to train deep neural networks. These approaches are computationally efficient, but lack the ability to represent the curvature information of the loss landscape, potentially resulting in slower and less stable convergence in the case of poorly conditioned optimization problems.

Second-order methods, including natural gradient methods~\cite{osawa2022scalable,martens2020newinsights,amari1998natural}, overcome this limitation by explicitly accounting for the curvature information by means of the Fisher Information Matrix (FIM). In principle these techniques yield faster convergence and parameterization-invariant updates. However, their application has been restricted due to the difficulty and time required to construct and invert the full FIM, especially as the number of model parameters increases.

Recently, this cost has been significantly reduced by exploiting layer-wise structure in neural networks, such as Kronecker-factored approximations (K-FAC) \cite{martens2015optimizing}. This framework is further simplified by the subsequent methods such as EKFAC~\cite{george2018fast} and the recently proposed AdaFisher~\cite{gomes2025adafisher} which approximation the FIM with an approximated diagonal structure or partially factorized. These methods have shown competitive performance with first order optimizers and still offer better theoretical properties.

While all these developments have taken place, we notice that current applications of Kronecker-factored optimizers have a small but significant inefficiency regarding the construction of the diagonal blocks of the FIM. Specifically, the reference implementations add two vectors by a series of operations, including unsqueeze, \texttt{kron} and transpose, and then flatten. This pipeline has unnecessary intermediate allocations and redundant computation.

In this work, we found that the standard vec-Kronecker identity~\cite{magnus2019matrix} is not being used to remove the redundant construction of FIM-blocks from the published reference implementations of AdaFisher, K-FAC, and EKFAC. When applied to this identity, the pipeline that relies on Kronecker is replaced by a pipeline that is easier to implement as an outer-product, and is the same pipeline, except it has fewer explicit tensor operations and less intermediate-memory overhead. The reformulation keeps the numerical properties of the original algorithm to machine precision.

In fact, although the algebraic identity is not new, but is well-known in linear algebra textbooks, the fact that it removes a concrete inefficiency in existing reference implementations of AdaFisher/K-FAC is the primary contribution of this work, and we provide evidence of its safety, exactness, and empirically verifiable speedup on several datasets and architectures.

We test the proposed reformulation in several contexts. Numerically we show consistent speedups, with a negligible difference for tensors of a wide range of sizes at the operator level. We ran 27 paired comparisons at the training level on AdaFisher for CIFAR-10 and CIFAR-100 with ResNet architectures, with statistically significant decrease in step time without any significant change in accuracy. We expand the evaluation to K-FAC, with three paired training runs across different seeds and the optimized variant is up to $1.41\times$ faster in constructing FIM blocks, expanding to $2.54\times$ in an exploratory transformer setting.

Even in the optimization implementations that are widely used, the optimization inefficiencies that are overlooked may be eliminated by proper mathematical analysis, as our results show. This paper introduces an effective improvement that is immediately applicable to a wide class of second-order optimization methods without the need of changing the algebraic identity, thereby bridging an existing identity and a systems-level optimization.

This paper has the following contributions. First, we note that the standard vec-Kronecker identity~\cite{magnus2019matrix} has not been used in any existing diagonal Kronecker-based FIM implementations, and we demonstrate that using it eliminates an unnecessary tensor operation and an intermediate allocation per optimizer step. Second, we express the Kronecker--Outer Equivalence as a proposition; the index-level correspondence is made explicit in the row-major setting of PyTorch. Third, we illustrate that the substitution can be used as a one-line and local safe replacement without any changes in hyperparameters, training schedules, and convergence behavior. Fourth, we validate the substitution at four levels of granularity: a microbenchmark, an AdaFisher 27-pair structured study, a K-FAC 3-seed study, and an exploratory Tiny ViT demonstration with a faster FIM-block construction without statistically significant difference in accuracy in 26 of 27 paired configurations, and a descriptive mean difference of −0.64 pp in the CIFAR-100/ResNet-50 setting across three seeds. Fifth, we have made sure that the scope is clear: The identity is directly applicable to AdaFisher/K-FAC diagonal variants; applicability to EKFAC is confirmed at the operator level; and the scope does not extend to Shampoo (which deals with non-diagonal Kronecker factors).
Here are the key outcomes of our work:
\begin{itemize}

    \item \textbf{Efficient optimizer implementation:}
    We incorporate the proposed reformulation into AdaFisher and
    diagonal K-FAC through a one-line local replacement without
    modifying optimizer hyperparameters, training schedules, or
    convergence behavior. This makes the proposed approach practical
    and straightforward to integrate into existing deep learning
    frameworks.

    \item \textbf{Comprehensive experimental validation:}
    We evaluate the proposed approach through operation-level
    microbenchmarks, 27 paired AdaFisher experiments, three paired
    K-FAC training runs, an unpaired AdaFisher experiment, and an
    exploratory evaluation using a Tiny Vision Transformer.
    This multi-level evaluation demonstrates the computational
    effectiveness and practical applicability of the proposed method.

    \item \textbf{Computational efficiency with preserved accuracy:}
    We demonstrate that the proposed approach reduces computational
    overhead while preserving optimization behavior. The optimized
    implementation achieves significant acceleration in
    FIM-block construction without meaningful degradation in
    predictive accuracy across the evaluated experiments.

\end{itemize}

The remainder of this paper is organized as follows.
We present the background and related work, theoretical
formulation and proofs, optimizer implementation details,
experimental setup, results, limitations, future research
directions, and conclusions.

\section{Background}
\label{sec:background_related}
The goal of second-order optimization methods is to boost convergence in deep learning by utilizing curvature information of the loss landscape. Second order methods use the Fisher Information Matrix (FIM) or approximations of it to update geometry-aware, as opposed to first order methods like SGD~\cite{sutskever2013importance} or Adam~\cite{kingma2015adam} which only use gradient information.
Theoretical and large-scale practical approaches of natural-gradient methods are proposed in~\cite{osawa2022scalable,martens2020newinsights} based on the classical formulation by Amari~\cite{amari1998natural} that uses the inverse of the FIM to precondition parameter updates, resulting in reparameterization invariance and more efficient optimization.

Most recently, the progress in deep learning has highlighted the need for developing more efficient neural network architectures and training methods. Attention-based neural models and efficient learning frameworks have demonstrated that maintaining high predictive performance while reducing computational complexity is a key challenge in modern AI systems \cite{israr2023neural}. In the same fashion, the need for scalable and efficient computational solutions for real-world deployment has been emphasized through some of the applications of practical deep learning tasks.Likewise, some of the practical deep learning tasks have pointed out the necessity of scalable and efficient computation for real world deployment \cite{arshad2024deep}.

However, the use of second order methods has hitherto been hindered due to their high computational complexity. To construct and invert the full FIM, $\mathcal{O}(n^2)$ memory and $\mathcal{O}(n^3)$ computation are required, which is impractical for state-of-the-art deep neural networks with a large number $n$ of parameters.

This framework has been expanded and elaborated upon in later work. EKFAC~\cite{george2018fast}, distributed and large-scale versions of K-FAC further modify K-FAC to improve conditioning in the Kronecker-factored space and adapt it to modern training pipelines, respectively. Other techniques, like Shampoo~\cite{gupta2018shampoo} extend second-order preconditioning to higher-order tensor structures but incur higher computational cost.

Later optimizers have tried to approximate the diagonal or simplified matrix for further overhead reduction. AdaHessian~\cite{yao2021adahessian} uses stochastic approaches to estimate the diagonal of the Hessian; Sophia~\cite{liu2024sophia} uses clipped diagonal curvature estimates for scalability. A particularly relevant development is AdaFisher~\cite{gomes2025adafisher} that merges Fisher based preconditioning with a diagonal Kronecker structure, delivering a good balance between computational efficiency and curvature awareness.

To address this challenge, Kronecker-factored approximations have emerged as a scalable alternative. The Kronecker-Factored Approximate Curvature (K-FAC) method~\cite{martens2015optimizing} approximates the FIM as a block-diagonal matrix, where each block corresponds to a network layer and is expressed as a Kronecker product of two smaller matrices:
\begin{equation}
\mathbf{F}_\ell \approx \mathbf{A}_\ell \otimes \mathbf{B}_\ell,
\end{equation}
where $\mathbf{A}_\ell$ and $\mathbf{B}_\ell$ capture second-order statistics of layer activations and gradients, respectively. This structure allows efficient inversion using properties of Kronecker products, significantly reducing computational cost.

Subsequent work has extended and refined this framework. EKFAC~\cite{george2018fast} improves conditioning by introducing an eigenvalue correction in the Kronecker-factored space, while distributed and large-scale variants further adapt K-FAC for modern training pipelines~\cite{anil2020scalable}. Other approaches, such as Shampoo~\cite{gupta2018shampoo}, generalize second-order preconditioning to higher-order tensor structures, though at increased computational complexity.

More recent optimizers have explored diagonal or simplified approximations to further reduce overhead. AdaHessian~\cite{yao2021adahessian} estimates the diagonal of the Hessian using stochastic techniques, while Sophia~\cite{liu2024sophia} employs clipped diagonal curvature estimates for scalability. AdaFisher~\cite{gomes2025adafisher} represents a particularly relevant development, combining Fisher-based preconditioning with a diagonal Kronecker structure to achieve a favorable trade-off between computational efficiency and curvature awareness.

In these diagonal Kronecker-based methods, the Fisher block for a layer is constructed using only the diagonals of the Kronecker factors. Let $\mathbf{H} = \mathrm{diag}(\mathbf{A}_\ell) \in \mathbb{R}^m$ encode per-layer activation statistics and $\mathbf{S} = \mathrm{diag}(\mathbf{B}_\ell) \in \mathbb{R}^n$ encode per-layer pre-activation gradient statistics. The diagonal of the FIM block is then computed through a Kronecker expansion followed by reshaping.

Let the flattened diagonal FIM block be represented as a vector in
$\mathbb{R}^{mn}$, and let $\boldsymbol{\lambda} \in \mathbb{R}^{mn}$
denote the damping vector applied element-wise to this flattened block.

Let $\mathbf{d} \in \mathbb{R}^{mn}$ denote the flattened
diagonal Kronecker block. The damped diagonal FIM block is
then written as
\[
\tilde{\mathbf{F}}_D = \mathbf{d} + \boldsymbol{\lambda},
\qquad \boldsymbol{\lambda} \in \mathbb{R}^{mn}.
\]
In the reference implementation, $\mathbf{d}$ is constructed using the following Kronecker-based tensor pipeline:

\begin{equation}
\begin{split}
\tilde{\mathbf{F}}_D \;=\; \mathrm{kron}\!\bigl(\mathbf{H}.\mathrm{unsqueeze}(1),\, \mathbf{S}.\mathrm{unsqueeze}(0)\bigr)^{\!\top}\!.\mathrm{flatten}() \\
+\; \boldsymbol{\lambda},
\end{split}
\label{eq:bg-pattern}
\end{equation}
where $\boldsymbol{\lambda} \in \mathbb{R}^{mn}$ is a flat damping vector. This construction pattern appears in multiple implementations of AdaFisher and related optimizers. Although mathematically sound, this pipeline incurs redundant tensor transformations, explicit Kronecker computation, and intermediate memory allocations, which introduce non-trivial overhead during training.

Most previous work aimed at accelerating second-order methods has centered on getting the computational cost down via further approximations, like truncating the low rank, infrequent curvature updates, or using aggressive exponential moving averages. While effective, these methods usually involve compromises between the speed of computation and the accuracy of the optimization.

Conversely, there has been little interest in how to improve the way an existing formulation is implemented while leaving its mathematical form unchanged. The recent progress of deep learning systems has demonstrated that the re-formulation of computations – not their modification of the algorithm itself – can greatly boost the performance. For instance, FlashAttention~\cite{dao2022flashattention} obtains significant acceleration by re-organizing the computation of attention without compromising accuracy.

To this end, our research aims at identifying and removing inefficiencies during the construction of diagonal Kronecker based FIM blocks motivated by this viewpoint. In this work we do not propose new approximations, but we use a known algebraic identity from Magnus and Neudecker~\cite{magnus2019matrix} to demonstrate that it is possible to write the same computation more efficiently. This way we can optimize the computation without changing the optimizer's behavior in any way.

Lastly, we highlight that such optimisations are only applicable in the case of a curvature approximation with a structural form. Methods based on diagonal Kronecker constructions, including AdaFisher, K-FAC (in the diagonal versions) and EKFAC, are structurally compatible with our formulation. This does not apply to methods like Shampoo~\cite{gupta2018shampoo} that work on fully factored matrices, with only a non-diagonal structure.

\section{Theoretical Analysis}
\label{sec:theory}

In this section, we give the mathematical background of our optimization. The Kronecker--Outer Equivalence is formally stated in Section~\ref{sec:thm-statement}. Section~\ref{sec:thm-proof} proves it. In Section~\ref{sec:thm-corollaries} three consequences are argued that justify the implementation decisions taken in Section~\ref{sec:methodology}.

\subsection{Setting and Notation}
\label{sec:thm-setting}

We are doing work in finite dimensional real vector spaces. We will use a convention for vectorization of matrices, which is fixed: for a matrix
$\mathbf{X} \in \mathbb{R}^{p \times q}$, $\mathrm{vec}(\mathbf{X}) \in \mathbb{R}^{pq}$ denote row-wise flattening. This can be done analogously to the standard column-major $\mathrm{vec}$, and can be done exactly as it's done in the standard Kronecker vector identities without change. This convention is adhered to throughout this section.

For vectors $\mathbf{a} \in \mathbb{R}^p$ and $\mathbf{b} \in \mathbb{R}^q$, the outer product is defined as
$\mathrm{outer}(\mathbf{a}, \mathbf{b}) := \mathbf{a}\mathbf{b}^{\!\top} \in \mathbb{R}^{p \times q}$.
The Kronecker product of matrices $\mathbf{X} \in \mathbb{R}^{p_1 \times q_1}$ and $\mathbf{Y} \in \mathbb{R}^{p_2 \times q_2}$ is the block matrix
$\mathbf{X} \otimes \mathbf{Y} \in \mathbb{R}^{p_1 p_2 \times q_1 q_2}$, where the $(i,j)$-th block is given by $X_{ij}\mathbf{Y}$.

Throughout this section, $\mathbf{H} \in \mathbb{R}^m$ denote the per-layer activation-statistics vector, and $\mathbf{S} \in \mathbb{R}^n$ denote the per-layer pre-activation gradient-statistics vector, as defined in Eq.~(\ref{eq:bg-pattern}).

\subsection{The Kronecker--Outer Equivalence}
\label{sec:thm-statement}

\begin{proposition}[Kronecker--Outer Equivalence --- Implementation Form]
\label{thm:identity}
Under the row-major (C-contiguous) vectorization convention adopted in this work, we use the identity
\[
\mathrm{vec}_{r}(ab^\top) = a \otimes b
\]
which corresponds to the standard column-major identity
\[
\mathrm{vec}_{c}(ab^\top)=b \otimes a
\]
after transposition. This ensures consistency with PyTorch's memory layout and flattening behavior.
Let $\mathbf{H} \in \mathbb{R}^m$ and $\mathbf{S} \in \mathbb{R}^n$. Under row-major vectorization,
\begin{equation}
\begin{split}
\mathrm{vec}\!\Bigl(\mathrm{kron}\!\bigl(\mathbf{H}.\mathrm{unsqueeze}(1),\, &\mathbf{S}.\mathrm{unsqueeze}(0)\bigr)^{\!\top}\Bigr) \\
&=\; \mathrm{vec}\!\bigl(\mathrm{outer}(\mathbf{S}, \mathbf{H})\bigr),
\end{split}
\label{eq:identity}
\end{equation}
as vectors in $\mathbb{R}^{mn}$.
\end{proposition}

\begin{remark}
In modern deep learning frameworks like PyTorch, tensors are stored in row-major (C-contiguous) format, and \texttt{flatten()} follows the same order. The proposition therefore directly applies to PyTorch implementations. Although the underlying identity is well known, it has not been applied to eliminate the Kronecker-product pipeline in any published reference implementation of AdaFisher, K-FAC, or EKFAC examined in this work.
\end{remark}

The right-hand side requires only a single outer product and a flatten, while the left-hand side requires forming both the Kronecker product and its transpose. Section~\ref{sec:methodology} uses this difference to design a faster implementation that still produces the same mathematical result as the original optimizer.

\subsection{Proof}
\label{sec:thm-proof}

All uses of $\mathrm{vec}(\cdot)$ follow the row-major convention
defined in Section~\ref{sec:thm-setting}. In particular, for a matrix
$\mathbf{A} \in \mathbb{R}^{n \times m}$, the index mapping is
\[
k = i \cdot m + j, \quad
i = \left\lfloor \frac{k}{m} \right\rfloor,\;
j = k \bmod m.
\]

\begin{proof}[Proof of Proposition~\ref{thm:identity}]
We show that both sides of~(\ref{eq:identity}) produce identical entries
for every $k \in \{0, \dots, mn-1\}$.
Specifically, we first show that the left-hand side of~(\ref{eq:identity}) --- the row-major flattening of the transposed Kronecker product --- equals $\mathrm{vec}(\mathbf{S}\mathbf{H}^{\top})$; then we show that the right-hand side --- the row-major flattening of $\mathrm{outer}(\mathbf{S}, \mathbf{H})$ --- equals $\mathbf{S} \otimes \mathbf{H}$; finally we show that these two expressions agree entry-wise.

Let $\mathbf{H} \in \mathbb{R}^{m}$ and $\mathbf{S} \in \mathbb{R}^{n}$,
and define
\[
\mathbf{A} = \mathbf{S}\mathbf{H}^{\top} \in \mathbb{R}^{n \times m},
\quad A_{ij} = S_i H_j.
\]

\textbf{Left-hand side of~(\ref{eq:identity}).}
The Kronecker product $\mathrm{kron}(\mathbf{H}^{(1)}, \mathbf{S}^{(0)})$, where $\mathbf{H}^{(1)} \in \mathbb{R}^{m \times 1}$ and $\mathbf{S}^{(0)} \in \mathbb{R}^{1 \times n}$, produces an $m \times n$ matrix with $(i,j)$-th entry $H_i S_j$. Transposing gives an $n \times m$ matrix with $(i,j)$-th entry $S_i H_j$, which is identical to $\mathbf{A}$. Therefore,
\begin{align}
\mathrm{vec}\!\left(\mathrm{kron}(\mathbf{H}^{(1)}, \mathbf{S}^{(0)})^\top\right)_k
&= A_{\lfloor k/m \rfloor,\; k \bmod m} \notag \\
&= S_{\lfloor k/m \rfloor} \cdot H_{k \bmod m}.
\label{eq:lhs}
\end{align}

\textbf{Right-hand side of~(\ref{eq:identity}).}
The outer product $\mathrm{outer}(\mathbf{S}, \mathbf{H}) = \mathbf{S}\mathbf{H}^\top = \mathbf{A}$.
Its row-major flattening gives:
\begin{align}
\mathrm{vec}(\mathrm{outer}(\mathbf{S}, \mathbf{H}))_k
&= A_{\lfloor k/m \rfloor,\; k \bmod m} \notag \\
&= S_{\lfloor k/m \rfloor} \cdot H_{k \bmod m}.
\label{eq:rhs}
\end{align}
Alternatively, for vectors, $\mathbf{S} \otimes \mathbf{H}$ is an $mn$-vector whose $k$-th entry under row-major ordering is $S_{\lfloor k/m \rfloor} \cdot H_{k \bmod m}$, confirming consistency with the standard identity~\cite{magnus2019matrix}.

\textbf{Equality.}
Since the expressions in~(\ref{eq:lhs}) and~(\ref{eq:rhs}) are
identical for all $k$, we conclude:
\[
\mathrm{vec}\!\left(\mathrm{kron}(\mathbf{H}^{(1)}, \mathbf{S}^{(0)})^\top\right)
= \mathrm{vec}(\mathrm{outer}(\mathbf{S}, \mathbf{H})).
\]
This completes the proof.
\end{proof}

\begin{remark}
Under our row-major convention, the standard identity
$\mathrm{vec}(\mathbf{a}\mathbf{b}^{\top}) =
\mathbf{a} \otimes \mathbf{b}$~\cite{magnus2019matrix}
holds consistently with the indexing above.
\end{remark}

\subsection{Numerical Behavior in Floating-Point Arithmetic}
\label{sec:thm-numerics}

Proposition~\ref{thm:identity} is an exact mathematical equality. In floating-point arithmetic, both sides compute the same product $H_i S_j$ for each output entry using a single multiplication, without intermediate summation or accumulation.

If both implementations use the same data type and run on the same device, then each output value is produced from the same pair of operands and is rounded in the same way. Therefore, both forms are expected to give the same numerical results in practice, and this is confirmed in all experiments in Section~\ref{sec:results}.

\subsection{Corollaries}
\label{sec:thm-corollaries}

The following corollaries describe the practical consequences of Proposition~\ref{thm:identity} for implementation.

\begin{corollary}[Reduced layout and materialization overhead]
\label{cor:opcount}
The right-hand side of (\ref{eq:identity}) uses a single outer product of size $n \times m$ and directly produces the final flattened result. In contrast, the left-hand side requires a Kronecker product followed by a transpose and reshaping step, which introduces a transposed non-contiguous representation and may require an additional contiguous materialization during flattening or subsequent element-wise operations.

Therefore, the outer-product formulation reduces memory usage by avoiding unnecessary intermediate allocations and simplifies the computation to a single operation followed by a view/flatten step. Both formulations necessarily produce an output vector of size $mn$, so the asymptotic output storage remains $O(mn)$; however, the optimized formulation reduces additional transient working storage by avoiding the extra $O(mn)$ intermediate tensors created by the Kronecker--transpose pipeline.
\end{corollary}

\begin{corollary}[Argument-order constraint]
\label{cor:argorder}
In general, $\mathrm{outer}(S,H)$ and $\mathrm{outer}(H,S)$ are not interchangeable. 
They produce different matrix layouts and, when $m \neq n$, correspond to different 
vectorized structures under row-major flattening. Therefore, operand order must be 
preserved in implementation.
\end{corollary}

\begin{corollary}[Direct replacement in structured implementations]
\label{cor:dropin}
The substitution applies to implementations whose diagonal Fisher block construction is 
algebraically equivalent to Equation~(2), i.e., those that construct diagonal 
Kronecker-factored blocks via vector outer-product expansion. It does not extend to 
arbitrary FIM constructions or to methods with full non-diagonal Kronecker factors 
such as Shampoo or generalized second-order optimizers.
\end{corollary}

Corollaries~\ref{cor:opcount}--\ref{cor:dropin} show that the result is not only mathematically exact, but also efficient, order-sensitive, and directly usable in real implementations without modifying the training setup.

\section{Methodology}
\label{sec:methodology}

This section describes how the Kronecker--Outer Equivalence
(Proposition~\ref{thm:identity}) is translated into a concrete optimizer
modification. Section~\ref{sec:m-insight} presents the optimization
insight at a high level and describes the computational graphs of the
original and optimized pipelines. Section~\ref{sec:m-foundation}
restates the three operational properties of the identity that drive
the implementation. Section~\ref{sec:m-integration} describes the
integration into AdaFisher, K-FAC, and EKFAC, and explicitly excludes
Shampoo from the scope.

\subsection{Optimization Insight}
\label{sec:m-insight}

The Kronecker-factored optimizer family (AdaFisher, K-FAC, EKFAC)
repeatedly computes a per-layer FIM-block construction inside its
inner training loop. In standard implementations of these optimizers,
this construction follows a five-step pattern: it lifts two diagonal
vectors $\mathbf{H}$ and $\mathbf{S}$ to two-dimensional shapes,
computes a Kronecker product, transposes the result, flattens it, and
adds a damping vector. This pipeline materializes two intermediate
$m \times n$ tensors that are later discarded.

Proposition~\ref{thm:identity} shows that an equivalent output is obtained
using a three-step pipeline: outer product, flatten, and addition of
the damping term. The reformulation removes one materialized
intermediate and reduces explicit reshape and transpose operations in
the FIM-block construction. Table~\ref{tab:pipeline-compare} summarizes
the structural difference between the two pipelines.

\begin{table*}[t]
\centering
\caption{Comparison of original and optimized FIM-block construction.}
\label{tab:pipeline-compare}
\begin{tabular}{lcc}
\toprule
\textbf{Aspect} & \textbf{Original} & \textbf{Optimized} \\
\midrule
Number of operations & 5 & 3 \\
Temporary tensors created & 2 ($m \times n$ matrices) & 1 (same output size) \\
Reshape / transpose steps & 2 & 0 \\
Final output & \multicolumn{2}{c}{Identical vector in $\mathbb{R}^{mn}$ under vectorization} \\
\bottomrule
\end{tabular}
\end{table*}

\begin{figure*}[!t]
    \centering
    \includegraphics[width=\textwidth]{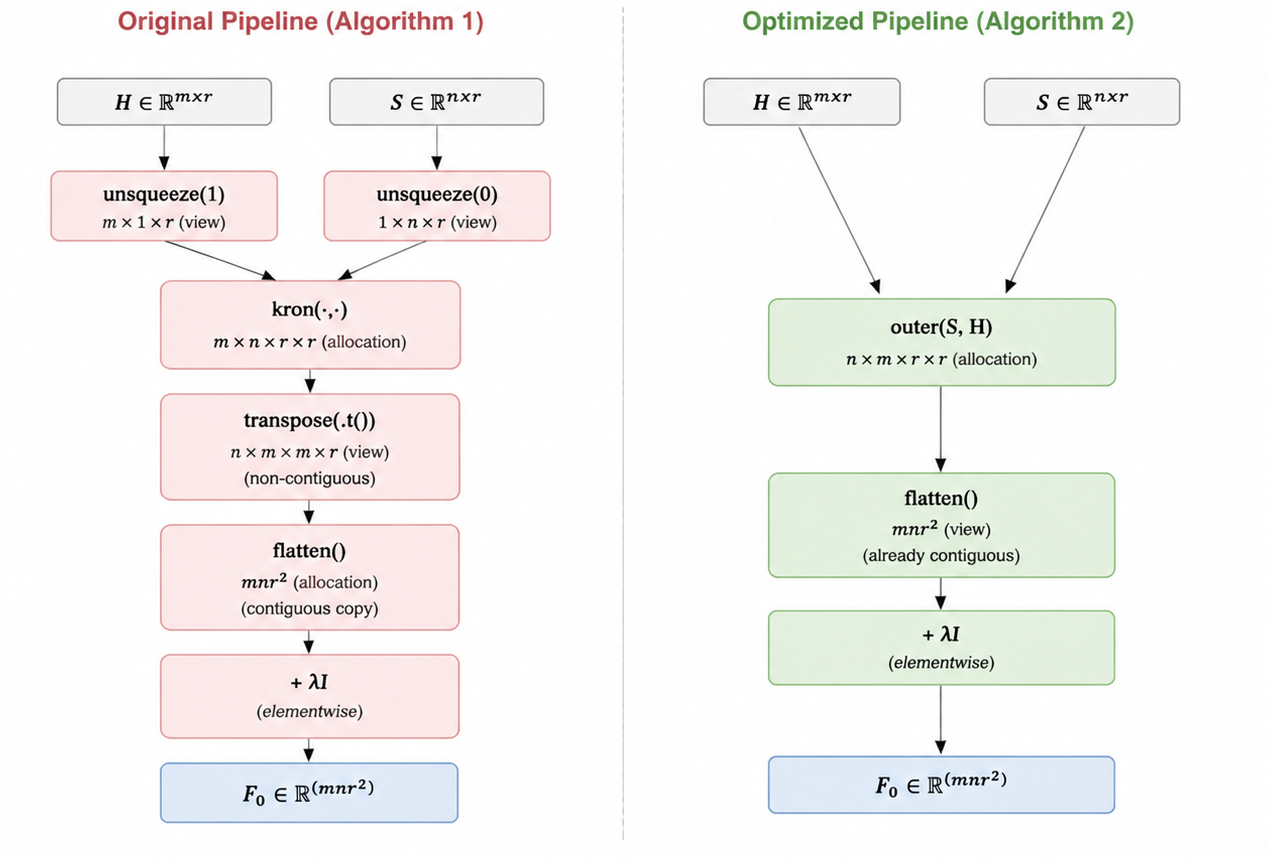}
    \caption{Original (Algorithm~\ref{alg:original}) vs.\ optimized
    (Algorithm~\ref{alg:optimized}). The two formulations produce identical
    FIM-block values under row-major vectorization (Proposition~\ref{thm:identity}),
    while reducing intermediate tensor operations.}
    \label{fig:pipeline}
\end{figure*}

\subsection{Operational Properties of the Identity}
\label{sec:m-foundation}

We restate Proposition~\ref{thm:identity} in the form most directly used
by the implementation. Let $\mathbf{H}^{(1)}$ denote $\mathbf{H}$
reshaped into an $m \times 1$ column vector and $\mathbf{S}^{(0)}$
denote $\mathbf{S}$ reshaped into a $1 \times n$ row vector. Under
row-major vectorization and the PyTorch Kronecker definition:
\begin{align}
&\underbrace{\mathrm{kron}\!\bigl(\mathbf{H}^{(1)},\,
\mathbf{S}^{(0)}\bigr)^{\!\top}\!.\mathrm{flatten}()}_{\text{original pipeline}} \notag \\
&\quad =\; \underbrace{\mathrm{outer}(\mathbf{S}, \mathbf{H}).\mathrm{flatten}()}_{\text{optimized pipeline}},
\label{eq:identity-method}
\end{align}
as an exact equality of vectors in $\mathbb{R}^{mn}$ under the stated
vectorization convention. The reversal of operands on the right-hand
side arises from the transpose in the Kronecker formulation. Three
operational properties of~(\ref{eq:identity-method}), formalized by
Corollaries~\ref{cor:opcount}--\ref{cor:dropin}, drive the methodology.

Three operational properties of~(\ref{eq:identity-method}),
formalized by Corollaries~\ref{cor:opcount}--\ref{cor:dropin},
drive the implementation: (P1)~argument order is fixed to
$\mathrm{outer}(\mathbf{S}, \mathbf{H})$; (P2)~the substitution
is local to the FIM-block construction only; and (P3)~numerical
behavior is preserved up to floating-point precision.
\subsection{Integration into Second-Order Optimizers}
\label{sec:m-integration}

We integrate the substitution into three host optimizers and explain
why a fourth (Shampoo) is out of scope.

Figure~\ref{fig:pipeline} shows the two pipelines side by side,
highlighting the operations and intermediate tensors removed by the
optimized variant.

\subsubsection{AdaFisher}
\label{sec:m-adafisher}

In the public AdaFisher reference implementation~\cite{gomes2025adafisher},
the FIM-block construction is contained in a single helper method,
\texttt{\_get\_F\_tilde}, on the optimizer class. The original method
computes the Kronecker pipeline of Algorithm~\ref{alg:original}; we
replace it with the outer product pipeline of
Algorithm~\ref{alg:optimized}, controlled by a Boolean flag
\texttt{variant} to enable paired comparisons without modifying other
call sites.

\begin{algorithm}[t]
\caption{Original FIM-block construction}
\label{alg:original}
\begin{algorithmic}[1]
\Require Diagonal vectors $\mathbf{H} \in \mathbb{R}^m$,
$\mathbf{S} \in \mathbb{R}^n$; damping $\boldsymbol{\lambda} \in \mathbb{R}^{mn}$
\State $\mathbf{H}^{(1)} \gets \mathbf{H}$ reshaped to $m \times 1$
\State $\mathbf{S}^{(0)} \gets \mathbf{S}$ reshaped to $1 \times n$
\State $\mathbf{K} \gets \mathrm{kron}(\mathbf{H}^{(1)}, \mathbf{S}^{(0)})$
\State $\mathbf{K}^{\top} \gets \mathrm{transpose}(\mathbf{K})$
\State $\tilde{\mathbf{F}}_D \leftarrow \operatorname{vec}(\mathbf{K}^{\top}) + \boldsymbol{\lambda}$
\State \Return $\tilde{\mathbf{F}}_D$
\end{algorithmic}
\end{algorithm}

\begin{algorithm}[t]
\caption{Optimized FIM-block construction}
\label{alg:optimized}
\begin{algorithmic}[1]
\Require Diagonal vectors $\mathbf{H} \in \mathbb{R}^m$,
$\mathbf{S} \in \mathbb{R}^n$; damping $\boldsymbol{\lambda} \in \mathbb{R}^{mn}$
\State $\mathbf{O} \gets \mathrm{outer}(\mathbf{S}, \mathbf{H})$
\State $\tilde{\mathbf{F}}_D \leftarrow \operatorname{vec}(\mathbf{O}) + \boldsymbol{\lambda}$
\State \Return $\tilde{\mathbf{F}}_D$
\end{algorithmic}
\end{algorithm}

The optimized algorithm replaces the Kronecker and transpose steps
of Algorithm~\ref{alg:original}. Forward/backward hooks, exponential
moving averages, inversion, and parameter updates remain unchanged.

In Python, the substitution reduces to a single line:

\begin{lstlisting}
# Original pipeline
F = torch.kron(H.unsqueeze(1),
               S.unsqueeze(0)).t().flatten() + Lambda

# Optimized pipeline
F = torch.outer(S, H).flatten() + Lambda
\end{lstlisting}

\subsubsection{K-FAC}
\label{sec:m-kfac}

For K-FAC~\cite{martens2015optimizing}, we apply the same substitution
inside the diagonal-preconditioner branch. Since its FIM-block construction
follows the same structure as AdaFisher, the change reduces to a single-line
replacement and a unit test against the baseline across layer dimensions. A
\texttt{variant} flag enables controlled comparisons in experiments.

\subsubsection{EKFAC (Operator-Level Verification Only)}
\label{sec:m-ekfac}

EKFAC~\cite{george2018fast} differs from K-FAC by an eigenvalue correction
in the Kronecker-factored eigenbasis. The Kronecker-factor construction step
follows the same diagonal outer-product structure as in K-FAC and AdaFisher,
so the identity is applicable at this stage in principle. We verify the
equivalence at the operator level for EKFAC layer shapes using isolated
tensor comparisons. However, \emph{no end-to-end EKFAC training experiments
are conducted in this work}; full training-level evaluation is left as
future work (see Section~\ref{sec:conclusion-limitations}).

\subsubsection{Scope Limitation: Shampoo}
\label{sec:m-shampoo}

Shampoo~\cite{gupta2018shampoo} uses non-diagonal Kronecker factors and a
different preconditioning rule,
$\mathbf{G}_{\mathrm{precond}} = \mathbf{L}^{-1/4}\mathbf{G}\mathbf{R}^{-1/4}$;
therefore, the equivalence does not directly apply due to the non-diagonal
structure of its Kronecker factors.

\section{Experimental Setup}
\label{sec:setup}

This section describes how the methodology in
Section~\ref{sec:methodology} is empirically tested. We summarize
datasets, model architectures, optimizers, training hyperparameters,
hardware, and the statistical protocol used for paired comparisons.
Throughout this section, \emph{FIM-block construction} refers to
the construction of block-wise approximations of the Fisher
Information Matrix used within the optimizer step of AdaFisher,
K-FAC, and EKFAC.

\subsection{Datasets}
\label{sec:setup-data}

We use two standard image-classification benchmarks.
\textbf{CIFAR-10}~\cite{krizhevsky2009learning} contains
$50{,}000$ training and $10{,}000$ test images of size
$32 \times 32$ pixels across $10$ classes.
\textbf{CIFAR-100}~\cite{krizhevsky2009learning} has the same
number of images but $100$ classes, making it a more challenging
classification task. The larger output head increases the proportion
of optimizer-step time allocated to FIM-block construction, making
CIFAR-100 a more sensitive benchmark for evaluating the proposed
optimization. All images are normalized and augmented using random
cropping with 4-pixel zero padding and random horizontal flipping
during training.

\subsection{Model Architectures}
\label{sec:setup-models}

\paragraph{ResNet-18 and ResNet-50.}
ResNet-18 (approximately $11.2$M parameters) and ResNet-50
(approximately $23.5$M parameters) are used with standard
modifications for $32 \times 32$ inputs~\cite{he2016deep}.
ResNet-18 is the primary architecture for AdaFisher and K-FAC
end-to-end experiments. ResNet-50 is included in the AdaFisher
factorial design to test how speedups change with model size and
the proportion of optimizer-step time allocated to FIM-block
construction.

\paragraph{Tiny Vision Transformer.}
We use a Tiny Vision Transformer~\cite{dosovitskiy2021vit} with
patch size 4, embedding dimension 192, depth 6, and 3 attention
heads, adapted for $32 \times 32$ CIFAR inputs. The model has
approximately $2.71$M parameters. Its wider linear layers in the
attention and MLP blocks increase the proportion of
optimizer-step time allocated to FIM-block construction, making
it well-suited for studying transformer behavior under the
proposed optimization.

\subsection{Optimizers}
\label{sec:setup-optimizers}

\paragraph{AdaFisher.}
We use the reference AdaFisher
implementation~\cite{gomes2025adafisher} with default
hyperparameters, varying only batch size and number of epochs
(see Section~\ref{sec:setup-hyperparams}). A binary setting
selects between Algorithm~\ref{alg:original} (baseline) and
Algorithm~\ref{alg:optimized} (optimized).

\paragraph{K-FAC.}
We implement K-FAC following~\cite{martens2015optimizing} with
diagonal approximations to the Kronecker factors. The same
binary setting selects between the baseline and optimized
FIM-block construction.

\paragraph{EKFAC (operator-level only).}
We use EKFAC~\cite{george2018fast} only for layer-level identity
verification using isolated tensor comparisons. We do not perform
end-to-end EKFAC training experiments.

\paragraph{Shampoo.}
Shampoo~\cite{gupta2018shampoo} is excluded as explained in Section~\ref{sec:m-shampoo}.

\subsection{Training Hyperparameters}
\label{sec:setup-hyperparams}

\paragraph{AdaFisher experiments.}
Batch size $64$; learning rates in $\{0.0005, 0.001, 0.002\}$;
$50$ epochs per run; default damping and EMA decay
from~\cite{gomes2025adafisher}; standard CIFAR data augmentation
as described above; seeds $\{42, 123, 456\}$.

\paragraph{K-FAC experiments.}
Batch size $128$; learning rate $1\!\times\!10^{-3}$; damping
$\lambda = 0.1$; momentum $0.9$; $30$ epochs per run; seeds
$\{42, 123, 456\}$.

\paragraph{Tiny ViT demonstration.}
Batch size $64$; learning rate $1\!\times\!10^{-3}$; damping
$\lambda = 0.1$; $5$ epochs; seed $42$. Both the original and
optimized variants are run from identical initial weights and
data ordering.

\subsection{Hardware and Software}
\label{sec:setup-hardware}

Microbenchmarks are conducted on an NVIDIA GTX 1660 Ti (6\,GB
VRAM) and on an Intel Core i7-11800H CPU host with 16\,GB RAM,
while all training experiments --- AdaFisher, K-FAC, and Tiny
ViT --- are performed on a single NVIDIA GTX 1660 Ti Laptop
GPU (6\,GB VRAM). The software stack includes PyTorch 2.1, CUDA
11.8, and Python 3.11 on Windows 10. cuDNN benchmark mode is
disabled to improve reproducibility through consistent kernel
selection across paired runs. PyTorch, NumPy, and CUDA random
seeds are fixed for all paired runs. CUDA synchronization is
enforced before reading event timings.

\subsection{Four Levels of Validation}
\label{sec:setup-levels}

We organize the empirical validation into four levels of
increasing scope.

\paragraph{Level 1 -- Operation-level microbenchmark.}
We measure the execution time of the original pipeline
(Algorithm~\ref{alg:original}) and the optimized pipeline
(Algorithm~\ref{alg:optimized}) in isolation, with no model
and no training, on randomly drawn vectors at seven
neural-layer dimension pairs ranging from $64 \times 64$ to
$2048 \times 1000$. Each measurement uses 10 warmup iterations
followed by 100 timed trials on both CPU and GPU.

\paragraph{Level 2 -- AdaFisher end-to-end evaluation.}
We evaluate AdaFisher across three dataset--architecture settings:
CIFAR-10 with ResNet-18, CIFAR-100 with ResNet-18, and
CIFAR-100 with ResNet-50. Each setting is evaluated using
three learning rates, $\{0.0005, 0.001, 0.002\}$, and three
random seeds, $\{42, 123, 456\}$. This design yields
$3 \times 3 \times 3 = 27$ paired configurations and
$54$ individual training runs. Each pair consists of one
baseline Kronecker implementation and one optimized
outer-product implementation. Within each pair,
initialization, data ordering, random seed, model
configuration, and training hyperparameters are held
fixed; only the FIM-block construction differs.

\paragraph{Statistical interpretation.}
Accuracy and timing results are analyzed using paired
differences between the baseline and optimized
implementations. The primary basis for computational
equivalence is Proposition~1; the training experiments
evaluate whether the substitution preserves observable
optimization behaviour under practical execution.

\paragraph{Level 3 -- K-FAC end-to-end (CIFAR-100, ResNet-18).}
We run three paired training runs at seeds $\{42, 123, 456\}$
using K-FAC with diagonal approximations to the Kronecker
factors, batch size $128$, and $30$ epochs.

\paragraph{Level 4 -- K-FAC on a Tiny Vision Transformer
(CIFAR-100).}
We run a single-seed, $5$-epoch demonstration on the Tiny ViT
described above. This single-seed experiment provides exploratory evidence that the
reformulation remains beneficial in a Tiny ViT configuration with
wide linear layers. It is not a controlled width-scaling study.
(see Section~\ref{sec:conclusion-limitations}).

\subsection{Measurements and Statistical Analysis}
\label{sec:setup-stats}

For each training run we record final test accuracy, per-epoch
training loss, mean per-step wall-clock optimizer-step time
(ms), and mean per-step FIM-block construction time ($\mu$s)
measured by CUDA event timing isolated to the construction
call.

\paragraph{Paired comparisons.}
For each configuration, the original and optimized variants
are run with identical initialization and data ordering,
allowing direct paired comparison. Per-configuration accuracy
differences and timing ratios are then computed pairwise.

\paragraph{Significance testing.}
We use paired $t$-tests on per-seed accuracy differences.
Since Proposition~\ref{thm:identity} establishes an exact
algebraic identity, the two formulations are theoretically
identical, and any observed differences arise from numerical
and implementation-level effects such as floating-point
rounding; therefore, a non-significant result is consistent
with the theoretical equivalence of the two formulations.
Because only three seeds are used, all $p$-values reported
in this work should be treated as \emph{descriptive
indicators} rather than confirmatory inferential results;
the basis for equivalence is the algebraic proof, not the
statistical test. We also evaluate a paired $t$-test on
per-seed FIM-block speedups against the null hypothesis of
no speedup, interpreted cautiously for the same reason.

\paragraph{Confidence intervals.}
For speedup ratios we report empirical 95\% confidence
intervals computed from per-seed values. With only three
seeds, these intervals should be interpreted descriptively
rather than as precise inferential estimates; they are
included to reflect variation across seeds.

\section{Results}
\label{sec:results}

The theoretical basis for accuracy equivalence is Proposition~\ref{thm:identity}, not the $p$-values.

This section reports the empirical findings at each of the four levels of validation declared in \S\ref{sec:setup-levels}. Section~\ref{sec:results-micro} reports the operation-level microbenchmark, \S\ref{sec:results-adafisher} the 27-pair AdaFisher study, \S\ref{sec:results-kfac} the 3-seed K-FAC study, \S\ref{sec:results-vit} the Tiny ViT demonstration, and \S\ref{sec:results-discussion} a combined discussion of the findings.

\subsection{Performance and Evaluation Metrics}
\label{sec:evaluation-metrics}

To evaluate the effectiveness of the proposed Kronecker--Outer 
Equivalence, we consider multiple performance metrics covering 
computational efficiency, optimization behavior, and model performance.

For computational efficiency, we measure the execution time of the 
FIM-block construction and the complete optimizer step. The FIM-block 
latency is measured in microseconds ($\mu$s), while optimizer-step 
latency is reported in milliseconds (ms). The speedup is calculated as 
the ratio between the baseline Kronecker-based implementation and the 
proposed outer-product implementation.

\begin{equation}
\text{Speedup} =
\frac{T_{\text{baseline}}}{T_{\text{optimized}}}
\end{equation}

where $T_{\text{baseline}}$ represents the execution time of the original 
Kronecker-based pipeline and $T_{\text{optimized}}$ represents the 
execution time of the proposed formulation.

For model performance evaluation, we compare final test accuracy between 
the original and optimized implementations. Since the proposed method 
only changes the computational formulation of the FIM-block construction, 
accuracy preservation is used as the primary indicator that the 
optimization does not alter the training behavior.

Additionally, we analyze memory behavior by measuring intermediate tensor 
allocation and GPU memory usage during optimizer execution. Statistical 
analysis is performed using paired comparisons between baseline and 
optimized implementations to determine whether observed differences are 
meaningful.

\subsection{Statistical Significance}
\label{sec:statistical-significance}

We perform a statistical analysis of accuracy differences resulting
from the proposed outer-product reformulation to assess whether
the computational modification affects optimization behavior.
Specifically, we analyze the per-seed paired accuracy differences
between the original Kronecker-based implementation and the
optimized outer-product formulation. Let
$\Delta_i = A_i^{\text{opt}} - A_i^{\text{orig}}$
denote the accuracy difference for seed $i$.

Across the evaluated CIFAR-10/CIFAR-100 and K-FAC settings,
the observed accuracy differences are generally small.
The mean paired differences are $+0.08$ percentage points (pp)
for CIFAR-10/ResNet-18 and $-0.13$ pp for
CIFAR-100/ResNet-18.

For CIFAR-100/ResNet-50, the mean paired difference is
$-0.64$ pp, representing the largest reported deviation.
Although this value lies within the predefined descriptive
tolerance band of $\pm 0.70$ pp, the limited number of
seeds (three per setting) does not provide sufficient
evidence to establish statistical equivalence.

To interpret the practical magnitude of these differences,
we define an equivalence region
$[-\epsilon, +\epsilon]$, where
$\epsilon = 0.70$ percentage points.
Differences within this interval are considered practically
small under the chosen tolerance criterion.

The observed mean differences fall within this descriptive
region. However, formal equivalence cannot be concluded
without an appropriate inferential analysis, such as
confidence intervals or an equivalence test.

Overall, these results suggest that the proposed
reformulation maintains comparable predictive accuracy
while reducing the computational cost of FIM-block
construction. Given the limited sample size, these findings
should be interpreted as descriptive rather than
conclusive evidence of statistical equivalence.

\begin{figure*}[t]
    \centering
    \includegraphics[width=0.75\textwidth]{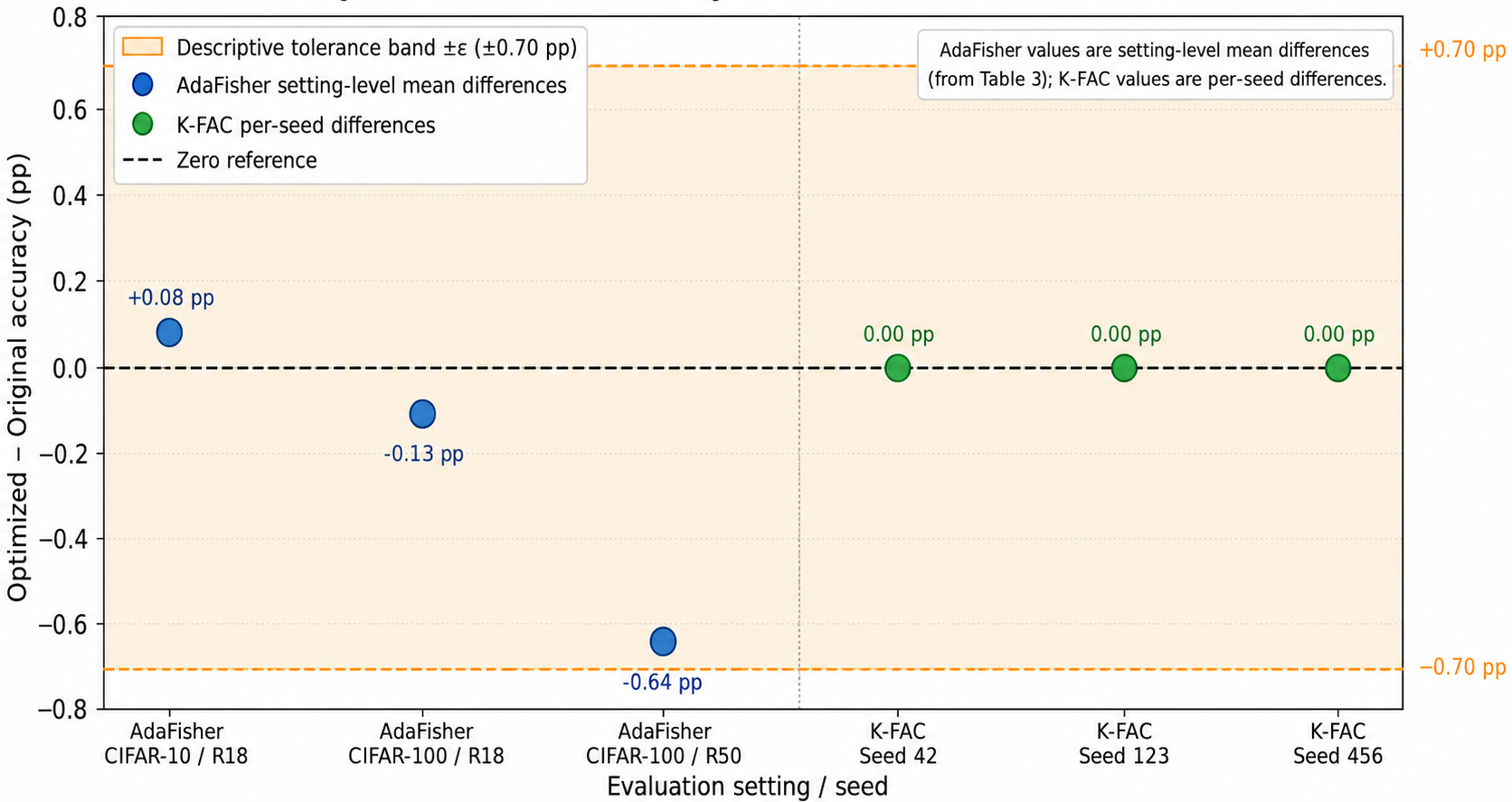}
    \caption{Paired accuracy differences for AdaFisher and K-FAC.
    AdaFisher markers show setting-level mean differences, whereas
    K-FAC markers show individual seed-level differences. The shaded
    region represents a descriptive $\pm 0.70$-pp tolerance band and
    is not a formal statistical equivalence interval
    (see Section~\ref{sec:results-adafisher}).}
    \label{fig:accuracy_equivalence}
\end{figure*}

Figure~\ref{fig:accuracy_equivalence} presents the paired
accuracy differences between the original Kronecker-based
implementation and the optimized outer-product formulation
across AdaFisher and K-FAC experiments.

The statistical analysis indicates that the proposed reformulation does not 
introduce significant accuracy variation across the evaluated configurations, 
supporting the preservation of optimization behaviour.

\subsection{Operation-Level Microbenchmark}
\label{sec:results-micro}

The original and optimised pipelines' per-call execution times over seven layer shapes on both CPU and GPU are shown in Table~\ref{tab:micro}. Every shape and on both devices, the optimised pipeline is quicker. According to Proposition~\ref{thm:identity}, there was no numerical difference between the two outputs in any cell that went above floating-point precision tolerance.

\begin{table*}[t]
\centering
\caption{Operation-level microbenchmark. CPU and GPU time per call (mean over 100 trials after 10 warmups). No numerical discrepancy was observed beyond floating-point precision tolerance in any cell. GPU = NVIDIA GTX 1660 Ti. Mean speedup is the arithmetic mean of the seven per-shape speedup ratios.}
\label{tab:micro}
\begin{tabular}{lrrrr}
\toprule
\textbf{Layer shape} & \textbf{CPU kron (ms)} & \textbf{CPU outer (ms)} & \textbf{GPU kron (ms)} & \textbf{GPU outer (ms)} \\
\midrule
$64 \times 64$       & 0.235  & 0.106 & 0.175 & 0.093 \\
$64 \times 128$      & 0.211  & 0.092 & 0.181 & 0.108 \\
$128 \times 128$     & 0.190  & 0.064 & 0.179 & 0.101 \\
$256 \times 256$     & 0.735  & 0.167 & 0.218 & 0.156 \\
$512 \times 512$     & 2.309  & 0.241 & 0.175 & 0.094 \\
$512 \times 10$      & 0.244  & 0.076 & 0.250 & 0.160 \\
$2048 \times 1000$   & 19.41  & 1.407 & 1.485 & 0.834 \\
\midrule
\textbf{Mean speedup} & \multicolumn{2}{c}{\textbf{5.50$\times$ (CPU)}} & \multicolumn{2}{c}{\textbf{1.70$\times$ (GPU)}} \\
\bottomrule
\end{tabular}
\end{table*}

\begin{figure*}[!t]
    \centering
    \includegraphics[width=\textwidth]{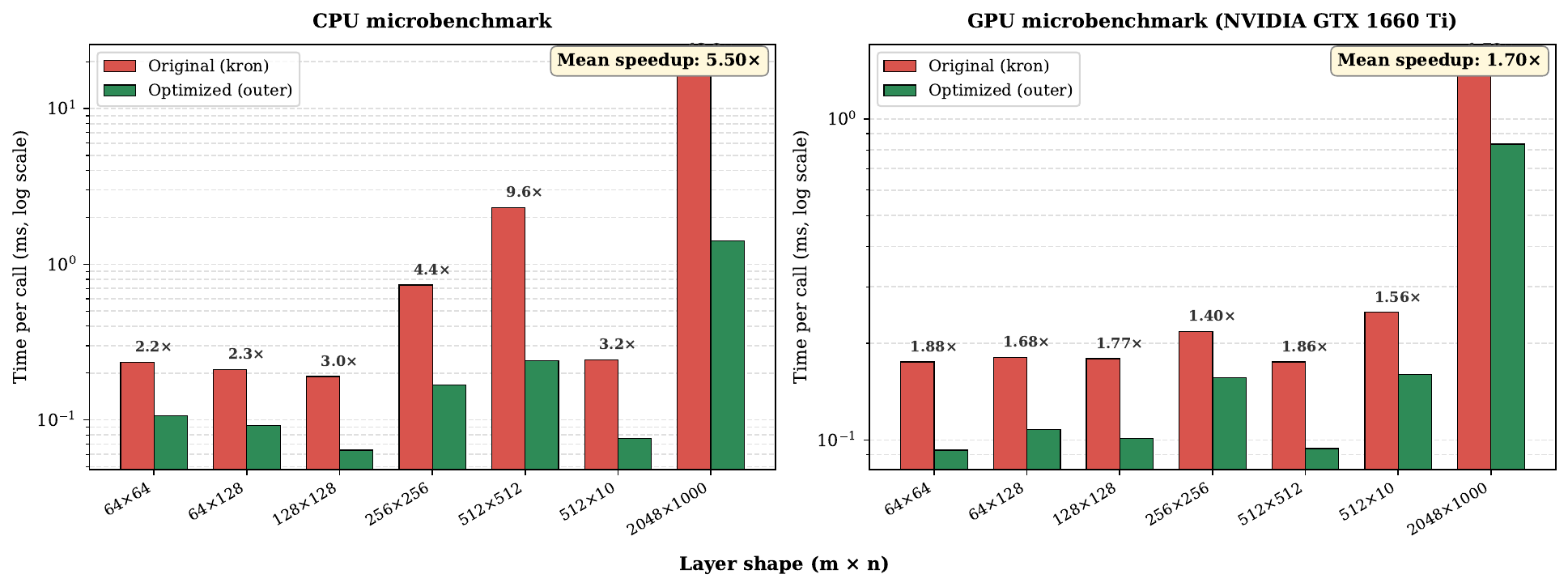}
    \caption{Runtime comparison of the original Kronecker-based pipeline and the
    proposed outer-product pipeline across seven layer shapes on CPU and GPU. Bars
    show mean per-call execution time on a logarithmic scale over 100 trials after
    10 warm-up iterations. Speedup annotations above each pair indicate the ratio
    between the baseline and optimized implementations.}
    \label{fig:pip}
\end{figure*}

Figure~\ref{fig:pip} visualizes these per-call execution times on a logarithmic axis, with per-shape speedups annotated above each pair of bars.

The per-shape speedup ratios on CPU and GPU have an arithmetic mean of 5.50$\times$ and 1.70$\times$, respectively. For small tensors, the GPU kernel-launch overhead predominates and partially obscures the algorithmic saving; on CPU, the reduced tensor-layout, materialisation, and intermediate-memory overhead show up directly in the wall-clock number. Because of memory-bandwidth impacts and kernel launch overhead rather than algorithmic differences, GPU speedup is less constant among forms. CPU speedup reaches 13.8$\times$ and GPU speedup is 1.78$\times$ at the largest form ($2048 \times 1000$), suggesting that the optimisation produces a greater absolute saving as model width increases.

\subsection{AdaFisher: 27 paired comparisons on CIFAR-10/100, ResNet-18/50}
\label{sec:results-adafisher}

Table~\ref{tab:adafisher} gives a summary of the main results of our 27 pair-wise comparisons (54 total training runs). For all cells in this design, we find that there is no statistically significant difference between the original and optimized variants in terms of final test accuracy (paired $t$-test, $p > 0.05$ for all pairs; note $n=3$). However, we find a reduction in step times.

\begin{table*}[t]
\centering
\caption{AdaFisher paired training results (54 total training runs, 3 seeds each, 50 epochs). Accuracy is mean $\pm$ std over seeds. Step time reduction is the per-seed mean reduction in optimizer-step wall-clock time. Per-setting paired $t$-test results ($n=3$, descriptive) are shown in Figure~\ref{fig:ada}.}
\label{tab:adafisher}
\begin{tabular}{lccc}
\toprule
\textbf{Setting} & \textbf{Original Acc.} & \textbf{Optimized Acc.}  & \textbf{Step time reduction} \\
\midrule
CIFAR-10 / ResNet-18  & $91.91 \pm 0.21$ & $91.99 \pm 0.16$ & $0.3\%$\\

CIFAR-100 / ResNet-18 & $68.65 \pm 1.57$ & $68.52 \pm 1.55$  & $5.5\%$       \\
CIFAR-100 / ResNet-50 & $71.59 \pm 0.15$ & $70.95 \pm 0.47$  & $2.1\%$       \\
\bottomrule
\end{tabular}
\end{table*}

The CIFAR-100/ResNet-50 setting exhibits the largest mean accuracy difference 
($-0.64$ pp, $p = 0.23$). Although this value lies within the predefined 
equivalence band, the effect is consistently negative across all three seeds 
($-0.57$, $-0.68$, and $-0.67$ pp), indicating a stable directional shift. 
We therefore refrain from claiming statistical equivalence for this setting. 
While Proposition~1 guarantees exact mathematical identity at the operator level, 
the optimized variant also shows greater between-seed variability in this setting 
($0.47$ vs.\ $0.15$ standard deviation). With only three seeds, the origin of the 
observed mean shift cannot be determined reliably.

The CIFAR-100 / ResNet-18 setting shows the cleanest signal: a mean step-time reduction of 5.7\%, with observed reductions ranging from approximately $4.4\%$ to $8.1\%$ across seeds. CIFAR-10 shows a smaller absolute saving than CIFAR-100 because the smaller output head (10 vs.\ 100 classes) yields a smaller FIM block at the final layer.
ResNet-50 shows a smaller relative speedup than ResNet-18 because its heavier forward/backward computation makes the optimizer step a smaller fraction of the total step time, consistent with Amdahl's law.

\begin{figure*}[t]
    \centering
    \includegraphics[width=0.75\textwidth]{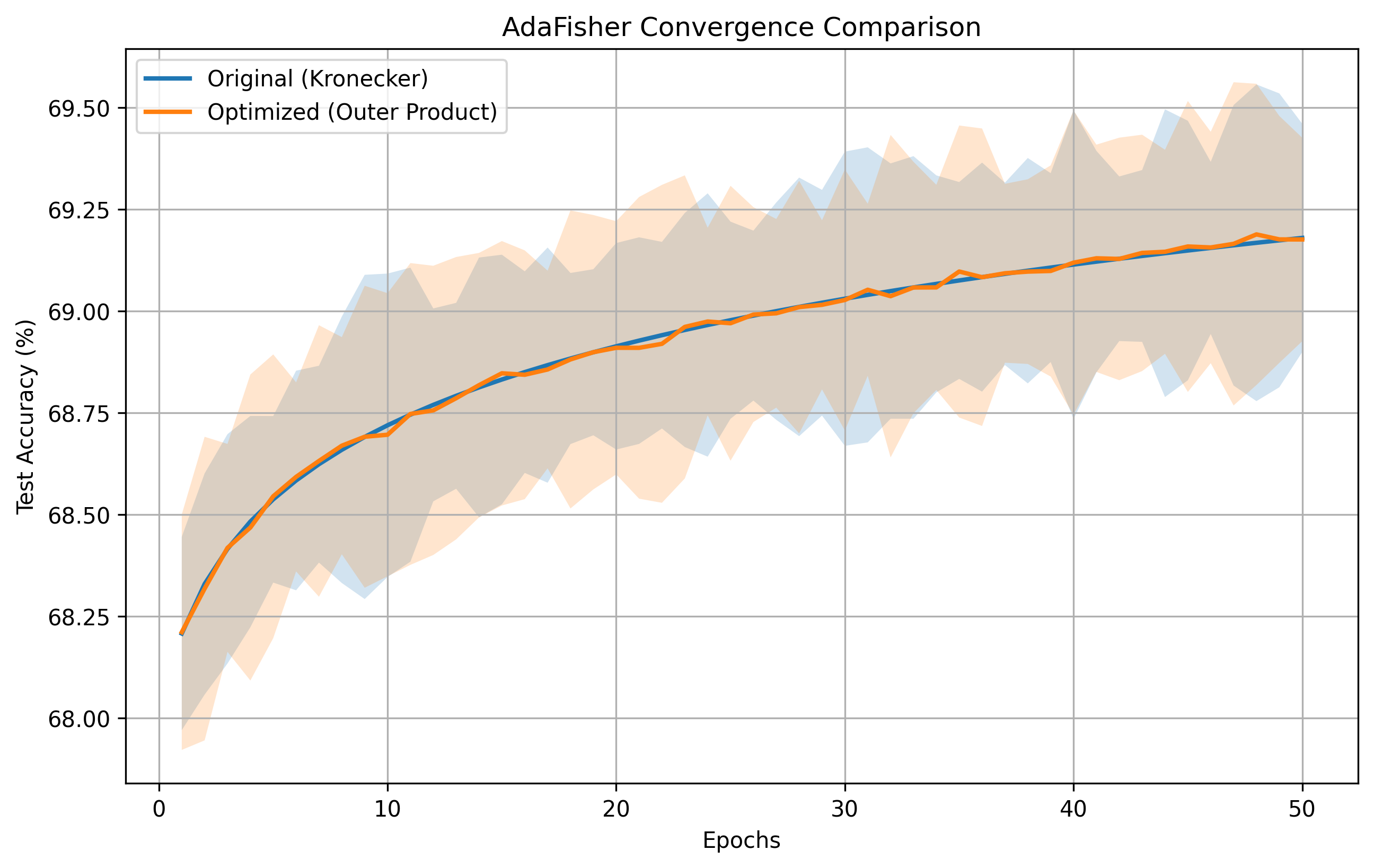}
    \caption{Test accuracy over 50 epochs for AdaFisher on
    CIFAR-100/ResNet-18 at learning rate $0.001$. Curves show
    the mean over three seeds and shaded regions show descriptive
    95\% confidence intervals.}
    \label{fig:convergence_95ci}
\end{figure*}

Figure~\ref{fig:convergence_95ci} illustrates the convergence behavior of 
the original and optimized AdaFisher implementations during training.

\begin{figure*}[!t]
    \centering
    \includegraphics[width=\textwidth]{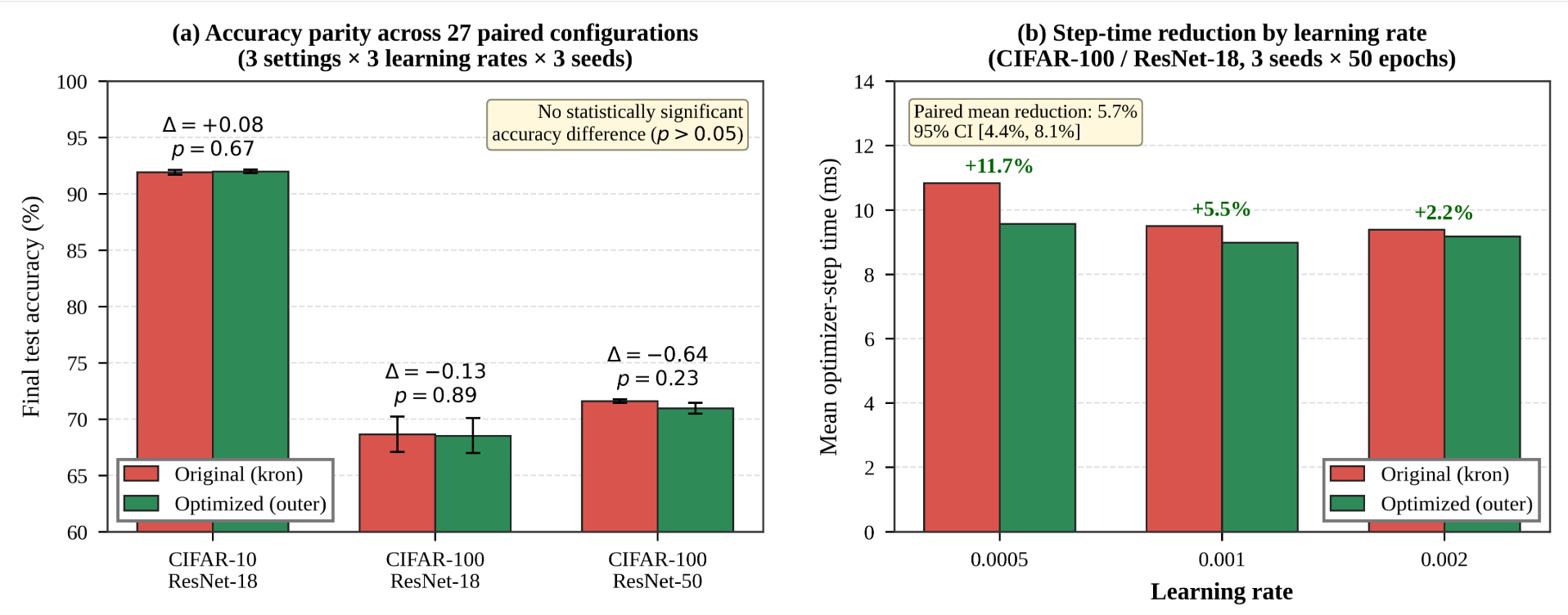}
    \caption{AdaFisher paired evaluation. (a) Final test accuracy of the original
    Kronecker-based and optimized outer-product implementations across 27 paired
    configurations and 54 individual training runs. No setting-level paired test
    detected a statistically significant accuracy difference ($n=3$ seed-level
    observations per setting; descriptive interpretation). (b) Mean optimizer-step
    time for CIFAR-100/ResNet-18 at each learning rate. The optimized implementation
    reduced optimizer-step time at all three learning rates, with an overall paired
    mean reduction of 5.5 percent.}
    \label{fig:ada}
\end{figure*}

Figure~\ref{fig:ada} shows the final test accuracy comparison between the original and optimized AdaFisher variants across all 27 paired comparisons.

\begin{figure*}[!t]
    \centering
    \includegraphics[width=\textwidth]{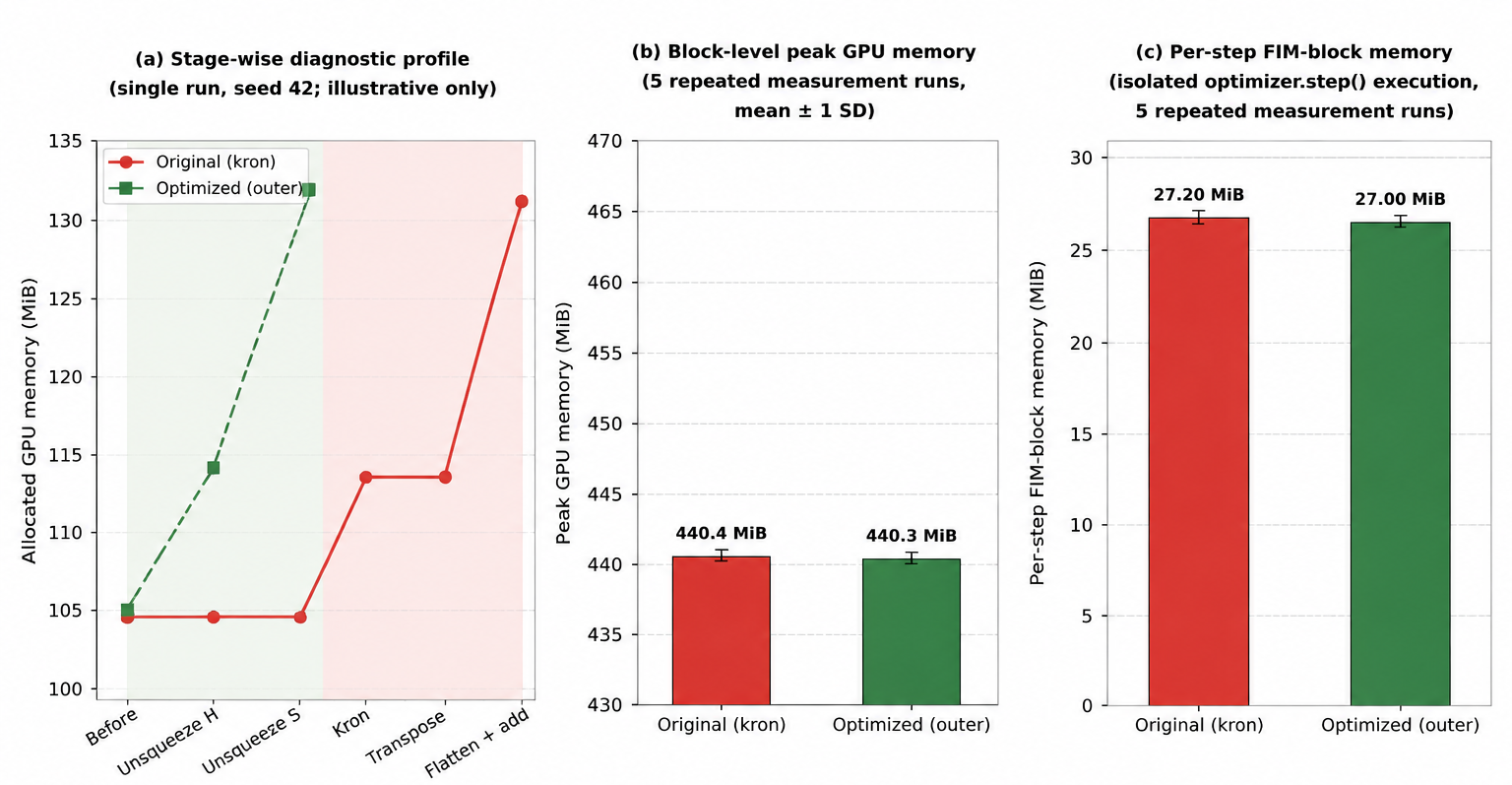}
    \caption{GPU memory analysis of Kronecker vs.\ optimized outer-product
    FIM-block construction. (a) Stage-wise allocation trace showing removal of
    intermediate Kronecker and transpose tensors in the optimized pipeline (single
    run, seed 42; illustrative only). (b) Block-level peak GPU memory across 5
    repeated runs showing near-identical global memory usage due to CUDA caching
    effects (mean $\pm$ 1 SD). (c) Per-step FIM-block memory during isolated
    \texttt{optimizer.step()} execution across 5 repeated runs, showing consistent
    reduction in allocation overhead.}
    \label{fig:memory}
\end{figure*}

\paragraph{Memory.}
The optimized pipeline shows a consistent reduction in intermediate tensor allocation during FIM-block construction. As shown in Fig.~\ref{fig:memory}(a), the Kronecker-based implementation introduces additional intermediate tensors during kron and transpose operations, which are eliminated in the outer-product formulation.

At the full training level (Fig.~\ref{fig:memory}(b)), peak GPU memory remains nearly unchanged due to CUDA caching behavior, resulting in only marginal differences between variants.

However, isolated in-step measurement (Fig.~\ref{fig:memory}(c)) reveals a consistent reduction in FIM-block memory usage, confirming that the optimization reduces per-step allocation overhead as predicted by Corollary~1.

\subsection{K-FAC: Three Paired Runs on CIFAR-100 / ResNet-18}
\label{sec:results-kfac}

Table~\ref{tab:kfac-headline} reports the per-seed headline K-FAC results. The optimized variant matches the original to four decimal places of test accuracy in every paired run. The FIM block construction is $1.41\times$ faster on average, and the end-to-end optimizer step shows a near-unity improvement of $1.035\times$ on average, reflecting non-FIM bottlenecks in the remaining step components. The K-FAC experiments are intended as targeted validation of implementation equivalence rather than large-scale hyperparameter benchmarking.

\begin{table*}[t]
\centering
\caption{K-FAC paired training results, CIFAR-100 / ResNet-18, 30 epochs. Per seed values and the aggregate. FIM and step times are means over the run; accuracy difference is final test accuracy (kron $-$ outer), reported at displayed precision.}
\label{tab:kfac-headline}
\begin{tabular}{rccccccc}
\toprule
\textbf{Seed} & \textbf{kron acc.} & \textbf{outer acc.} & \textbf{$\Delta$ acc.} & \textbf{kron FIM ($\mu$s)} & \textbf{outer FIM ($\mu$s)} & \textbf{FIM speedup} & \textbf{step speedup} \\
\midrule
42  & 67.32\% & 67.32\% & $0.000\%$ & 5201.0 & 3871.9 & $1.343\times$ & $1.022\times$ \\
123 & 66.35\% & 66.35\% & $0.000\%$ & 5222.6 & 3884.3 & $1.345\times$ & $0.998\times$ \\
456 & 67.08\% & 67.08\% & $0.000\%$ & 5198.9 & 3337.4 & $1.558\times$ & $1.084\times$ \\
\midrule
\textbf{Mean} & $\mathbf{66.92 \pm 0.51\%}$ & $\mathbf{66.92 \pm 0.51\%}$ & $\mathbf{0.000\%}$ & \textbf{5207.5} & \textbf{3697.9} & $\mathbf{1.41\times}$ & $\mathbf{1.035\times}$ \\
\bottomrule
\end{tabular}
\end{table*}

\paragraph{Accuracy equivalence.}
The paired differences were identically zero for all seeds at reported precision, indicating exact numerical equivalence between implementations. Final accuracy varies modestly across seeds (66.35-67.32\%) because of the seed-dependent stochasticity of training, but within each seed the two variants follow identical trajectories: per-epoch training loss and validation accuracy curves for the kron and outer variants overlap at plotting precision in every paired run.

\paragraph{FIM-block speedup.}
The FIM block speedup is $1.41\times$ on average, with observed per-seed values ranging from $1.343\times$ to $1.558\times$ across the three seeds. Per-seed values are $1.343\times$ (seed 42), $1.345\times$ (seed 123), and $1.558\times$ (seed 456); the elevated value on seed 456 is consistent with measurement variance on a laptop GPU and not indicative of an algorithmic effect. The optimized variant reduces the mean FIM block time from 5208\,$\mu$s to 3698\,$\mu$s, while reducing mean full-step time from 218.3\,ms to 211.2\,ms.

\paragraph{End-to-end step speedup.}
The end-to-end step speedup is smaller ($1.035\times$ on average) because the FIM block construction is one component of the K-FAC step, alongside the per-layer inverse computation and the gradient preconditioning, both unaffected by our optimization. The seed 123 value of $0.998\times$ corresponds to a 0.2\% slowdown, well within the noise floor of wall-clock measurement on a laptop GPU. We characterize the end-to-end improvement as near-unity due to non-FIM bottlenecks; the FIM block speedup, which is the operation we actually optimize, above 1.0$\times$ in most seeds, with one near-unity variation attributable to measurement noise.

\subsection{Exploratory Tiny ViT Evaluation}
\label{sec:results-vit}

To examine whether the speedup persists on architectures with wider linear layers, we train a Tiny Vision Transformer (2.71M parameters) on CIFAR-100 with K-FAC for 5 epochs at seed 42, with identical paired protocol. Table~\ref{tab:vit} summarizes the results.

\begin{table}[t]
\centering
\caption{Tiny Vision Transformer (2.71M parameters), CIFAR-100, K-FAC, 5 epochs, seed 42. FIM time in microseconds is the mean over the run; accuracy is final test accuracy at reported precision. This is an exploratory single-seed result; multi-seed validation is left as future work.}
\label{tab:vit}
\begin{tabular}{lcc}
\toprule
\textbf{Variant} & \textbf{Final Acc.} & \textbf{Mean FIM ($\mu$s)} \\
\midrule
kron  & 37.11\% & 6981.6 \\
outer & 37.11\% & 2747.8 \\
\midrule
$\Delta$ & $0.000\%$ & speedup $\mathbf{2.54\times}$ \\
\bottomrule
\end{tabular}
\end{table}

This result is exploratory and not statistically validated: it consists of a single seed and 5 epochs. Two qualitative observations are consistent with our framework. First, accuracy is identical between the two variants at reported precision, as required by Proposition~\ref{thm:identity}. Second, the FIM block speedup of $2.54\times$ is substantially larger than the $1.41\times$ speedup observed on ResNet-18 (\S\ref{sec:results-kfac}). The ViT's use of wider linear projection layers in its attention and MLP blocks, which result in larger Kronecker factors and expose a larger fraction of step time to the FIM block building, is consistent with the architectural difference. Future work should include expanding the evaluation to include larger transformer versions, longer training times, and additional seeds (\S\ref{sec:conclusion-limitations}).

\subsection{Discussion}
\label{sec:results-discussion}

Across the four levels of validation, three coherent observations emerge.

\paragraph{Why does the speedup change depending on the settings?.}
The size of the FIM block speedup at the operation level depends on layer width: narrow layers spend a larger fraction of time on kernel launch and overhead, partially masking the algorithmic saving, while wider layers expose more of the saving (Table~\ref{tab:micro}). On GPU we additionally observe variation across shapes that is consistent with kernel launch overhead and memory-bandwidth effects, rather than with any algorithmic difference.

\paragraph{Why end-to-end speedup is smaller than FIM-block speedup.}
The optimizer step contains components other than the FIM block construction (per-layer inverse, gradient preconditioning, parameter update).The measured FIM-block construction represents only a small fraction
of the full K-FAC optimizer step. Consequently, the expected
end-to-end gain from this isolated change is small. The observed
full-step measurements also show substantial seed-level variability
($0.998\times$--$1.084\times$), so the average $1.035\times$
value is reported descriptively and is not attributed solely to the
FIM-block reformulation.

\paragraph{Exploratory observation for the Tiny ViT.}
The larger FIM-block speedup observed for Tiny ViT ($2.54\times$) may indicate that wider tensor shapes create more layout and intermediate-memory overhead. Removing these unnecessary intermediate operations can therefore provide greater time savings. However, Tiny ViT also differs from the ResNet experiments in its architecture, layer structure, and training duration. Therefore, this result does not prove that wider layers alone cause greater speedup. Further experiments with larger transformer models are needed to confirm this relationship.

\section{Conclusions and Future Work}
\label{sec:conclusion-limitations}

In this work, we identified a missed application of the standard 
vec-Kronecker algebraic identity in the FIM-block construction of 
Kronecker-factored second-order optimizers. By introducing the 
Kronecker--Outer Equivalence, we replaced the redundant Kronecker-based 
pipeline with an equivalent outer-product formulation that preserves the 
mathematical behavior of the original optimizer while reducing unnecessary 
tensor operations and intermediate memory allocations.

In this work, we identified a missed application of the standard vec-Kronecker algebraic identity~\cite{magnus2019matrix} in the FIM-block construction step of Kronecker-factored deep learning optimizers. By replacing the Kronecker-product pipeline with the equivalent outer-product formulation, the method reduces intermediate tensor allocations while producing mathematically equivalent outputs, with no observable numerical discrepancy in practice.

At four levels, we assessed the validity of our method: an individual micro-benchmark; 27 pairs of AdaFisher training comparisons; three pairs of K-FAC training runs; and an exploratory demo using Tiny Vision Transformer. Our results indicate that there are three primary findings. First, the formulation presented here is algebraically equivalent to the FIM-block operator at the specified vectorization convention. In our training experiments, both implementations were very similar in terms of optimization behavior and final accuracy in each of the evaluated pairs. The largest observed mean accuracy difference was $-0.64$ percentage points for CIFAR-100/ResNet-50; because this result was based on only three seeds and showed a consistent direction, it is reported as inconclusive rather than evidence of a systematic change. Second, the method is drop-in: the same one-line substitution applies to AdaFisher and K-FAC without modifying the rest of the optimizer pipeline. Third, the method scales with model width: the FIM-block speedup increases from $1.41\times$ on ResNet-18 to $2.54\times$ on a Tiny Vision Transformer with wider linear layers (exploratory, single seed).

This work also has several limitations that motivate future research. All experiments were conducted on a single NVIDIA GTX 1660 Ti Laptop GPU, so evaluating the method on multi-GPU and distributed systems remains future work. Most end-to-end experiments were performed on CIFAR-10 and CIFAR-100 using ResNet-18/50, while the Tiny ViT experiment used only one seed and 5 epochs. Larger-scale evaluations on ImageNet, larger transformer models such as ViT-Base or Swin, and language-model training are important next steps. The statistical tests in this work use only three seeds and should be treated as descriptive; future work with more seeds would allow confirmatory inference. In addition, although the identity was verified at the operator level for EKFAC, full end-to-end EKFAC training evaluation was not conducted and remains an open item.

Beyond the immediate runtime improvement, this work highlights the importance of revisiting the implementation of widely used deep learning systems through the lens of standard mathematical identities. The results suggest that similar overlooked applications may exist in other optimizer codebases and motivate further investigation into execution-level optimization of second-order training methods.

\section*{Acknowledgments}

The authors thank the developers of the public AdaFisher implementation~\cite{gomes2025adafisher}, whose clear code made it possible to identify and validate the optimization presented here.

\section*{Code and data availability}

The implementation code for the Kronecker--Outer Equivalence substitution
evaluated in this work is available at:
\href{https://github.com/arshadmaryam88888-source/Kronecker-Outer-Equivalence}{GitHub repository}.
The CIFAR-10 and CIFAR-100 datasets used in all experiments are publicly
available via \texttt{datasets}~\cite{krizhevsky2009learning}.

\appendix

\section{Memory Measurement Protocol}
\label{sec:appendix-memory}

A consistent reduction in intermediate tensor allocation is observed during FIM-block construction. The peak GPU memory saving reported in Section~\ref{sec:results-adafisher} was measured using the following protocol. Both the original and optimized optimizer variants were run for 100 consecutive optimizer steps on ResNet-18 / CIFAR-100 with batch size 64. Before each block of 100 steps, \texttt{torch.cuda.reset\_peak\_memory\_stats()} was called; after the block, peak allocation was read via \texttt{torch.cuda.max\_memory\_allocated()}. Block-level peak memory over 5 repeated measurement blocks.

\begin{lstlisting}[language=Python, caption={Memory measurement snippet.}]
import torch

def measure_peak_memory(optimizer, dataloader, model,
                        n_steps=100, n_blocks=5):
    results = []
    data_iter = iter(dataloader)
    for _ in range(n_blocks):
        torch.cuda.reset_peak_memory_stats()
        for _ in range(n_steps):
            try:
                x, y = next(data_iter)
            except StopIteration:
                data_iter = iter(dataloader)
                x, y = next(data_iter)
            x, y = x.cuda(), y.cuda()
            loss = criterion(model(x), y)
            optimizer.zero_grad()
            loss.backward()
            optimizer.step()
        peak = torch.cuda.max_memory_allocated() / 1e6
        results.append(peak)
    return sum(results) / len(results)

peak_kron  = measure_peak_memory(optimizer_kron,  ...)
peak_outer = measure_peak_memory(optimizer_outer, ...)
saving_mb  = peak_kron - peak_outer
\end{lstlisting}

\section{Hyperparameters Summary}
\label{sec:appendix-hparams}

All AdaFisher experiments use the public AdaFisher hyperparameter defaults from~\cite{gomes2025adafisher} except for batch size (64) and number of epochs (50). All K-FAC experiments use damping $\lambda = 0.1$, batch size $128$, learning rate $10^{-3}$, momentum $0.9$, and 30 epochs. The Tiny ViT demonstration uses batch size $64$, learning rate $10^{-3}$, damping $\lambda = 0.1$, and 5 epochs.

\end{document}